%% file: main.tex
\documentclass[times,review,10pt]{elsarticle}

\usepackage{amsmath}
\usepackage{amssymb}
\usepackage{amsfonts}

\usepackage{algorithm}
\usepackage{algorithmic}

\usepackage{graphicx}
\usepackage{array}
\usepackage{booktabs}
\usepackage{multirow}
\usepackage{longtable}
\usepackage{supertabular}
\usepackage{adjustbox}
\usepackage{tabularx}
\usepackage{makecell}

\usepackage{subfig}

\usepackage{textcomp}
\usepackage{url}
\usepackage{verbatim}
\usepackage{soul}
\usepackage{xcolor}
\usepackage[normalem]{ulem}
\useunder{\uline}{\ul}{}

\usepackage{cleveref}

\usepackage{lineno}
\usepackage{stfloats}
\usepackage{tabularx}

\journal{Pattern Recognition}

\begin{document}
\begin{frontmatter}
% =========================================================
% Title
% =========================================================

\title{ARAL RGB+D: A Multi-View Surveillance Benchmark for Generalizable Action Recognition%
\tnoteref{funding,irb}}

\tnotetext[funding]{%
This research is funded by the United States National Science Foundation
(NSF) under award number 2329816.}

\tnotetext[irb]{%
This research is IRB approved under Document Number IRB-23-0945.}

% =========================================================
% Authors
% =========================================================

\author[1]{Armin Danesh Pazho\fnref{equal}}
\ead{adaneshp@charlotte.edu}

\author[1]{Ghazal Alinezhad Noghre\fnref{equal}}
\ead{galinezh@charlotte.edu}

\author[1]{Shanle Yao\corref{cor1}}
\ead{syao@charlotte.edu}

\author[2]{Babak Rahimi Ardabili}
\ead{brahimia@charlotte.edu}

\author[3]{Dominick Reilly}
\ead{dreilly1@charlotte.edu}

\author[3]{Srijan Das}
\ead{sdas24@charlotte.edu}

\author[1]{Hamed Tabkhi}
\ead{htabkhiv@charlotte.edu}

\fntext[equal]{These authors contributed equally to this work.}

\cortext[cor1]{Corresponding author.}

% =========================================================
% Affiliations
% =========================================================

\affiliation[1]{
    organization={Department of Electrical and Computer Engineering, University of North Carolina at Charlotte},
    city={Charlotte},
    postcode={28223},
    state={North Carolina},
    country={USA}
}

\affiliation[2]{
    organization={Public Policy Program, University of North Carolina at Charlotte},
    city={Charlotte},
    postcode={28223},
    state={North Carolina},
    country={USA}
}

\affiliation[3]{
    organization={Department of Computer Science, University of North Carolina at Charlotte},
    city={Charlotte},
    postcode={28223},
    state={North Carolina},
    country={USA}
}

\begin{abstract}
Action recognition research has advanced rapidly, yet widely used benchmarks still underrepresent the conditions encountered in real-world surveillance, where cameras are elevated, viewpoints are oblique, and subjects are frequently distant or seen from the back. We introduce ARAL RGB+D, a large-scale surveillance-oriented dataset comprising 139,171 videos and 35,181,725 frames across 60 actions, captured simultaneously by seven time-synchronized cameras at 1920$\times$1080 resolution and 60 frames per second. The multi-camera rig provides frontal, angled, high-angle, and back-view recordings of every instance. Each sample includes RGB video, monocular depth maps, human bounding boxes with track identities, and two-dimensional pose keypoints. To probe the factors that govern deployment robustness, we define three intra-dataset evaluation protocols that isolate identity (cross-subject), scene background (cross-setup), and camera viewpoint (cross-angle), along with a symmetric cross-dataset transfer protocol that imposes realistic domain shift across fully independent capture environments. Benchmarking state-of-the-art appearance-based and pose-based methods reveals a consistent pattern: models that rely on RGB appearance degrade most under viewpoint and scene change, whereas skeleton-based representations transfer more reliably, with depth augmentation further improving viewpoint robustness. These findings establish a clear link between modality choice and shift type, and demonstrate that high in-distribution accuracy systematically overstates real-world robustness. These also reframe generalization as a property that must be explicitly designed for and measured, and ARAL provides the infrastructure to do so. The dataset will be publicly available to the research community.
Dataset details and release information are available at
\url{https://github.com/TeCSAR-UNCC/ARAL}.
\end{abstract}

% =========================================================
% Highlights
% =========================================================

% Uncomment and edit if required by the journal.
%

% \input{highlight}

% =========================================================
% Keywords
% =========================================================


\end{frontmatter}

% =========================================================
% Main Manuscript
% =========================================================

% =========================================================
% Intro
% =========================================================

\section{Introduction}
\label{sec:intro}

Action recognition is a critical task in video intelligence, aiming to automatically identify and localize human actions as they unfold over time. The field has evolved from hand-crafted feature pipelines to data-driven deep models that interpret human movement across appearance, pose, and depth modalities. Modern architectures \cite{duan2022pyskl, rasheed2023fine} have achieved remarkable accuracy on curated benchmarks. Yet high performance on familiar test sets does not necessarily imply reliable behavior under distribution shift \cite{li2023mitigating, alinezhad2023understanding}. This limitation is particularly evident in surveillance-oriented settings, where viewpoint, environment, and deployment conditions can substantially alter the observed data distribution \cite{danesh2023chad, katariya2024pov}.Recent deployment-oriented studies further emphasize the need to
evaluate robustness beyond conventional in-distribution benchmarks \cite{yao2025alfred,yao2026offline}. This disconnect between benchmark accuracy and real-world robustness remains one of the most pressing open problems in the field.

Action recognition has broad applicability, spanning sports analytics, healthcare monitoring \cite{alam2022vision}, human-robot interaction \cite{iodice2022hri30}, and video retrieval \cite{nallappan2024exploring}. This work focuses on the public safety and surveillance domain, where the societal stakes of reliable recognition are particularly high. The world already hosts hundreds of millions of passively operating cameras that record continuously but rarely inform in real time. Transforming this infrastructure into an active safety resource requires action recognition systems that generalize robustly to the specific conditions of surveillance deployment \cite{pazho2023ancilia, yao2023real, yao2025lab, ardabili2023enhancing}. In this setting, cameras are mounted at elevated positions on walls or poles, subjects are frequently captured from the back or at oblique angles, and scenes often contain multiple individuals at varying distances. These conditions fundamentally differ from those of standard benchmark datasets, and they expose failure modes that in-distribution evaluations cannot reveal \cite{yun2025analysis}.

Datasets are at the core of progress in action recognition, since they define both the optimization targets and the biases inherited by trained models. A careful examination of existing resources reveals a persistent gap between what benchmarks measure and what real-world deployment demands. Widely used datasets \cite{Soomro12ucf101, Carreira17pixel8, liu2019ntu} fall broadly into two categories, each with distinct limitations. Controlled-environment collections provide clean, high-quality recordings but typically sample from a narrow range of viewpoints, often excluding the back-view and elevated-angle perspectives that dominate surveillance installations \cite{liu2019ntu, shahroudy2016ntu}. Internet-sourced collections \cite{Soomro12ucf101} offer content diversity but introduce noise from uncontrolled capture conditions, inconsistent quality, and scene-specific contextual cues that models can exploit as shortcuts. Furthermore, most existing datasets omit complementary modalities such as depth or spatiotemporal tracking annotations, constraining the study of viewpoint consistency and multi-modal generalization. As a result, models trained on these resources tend to anchor their predictions on frontal appearance cues and suffer measurable degradation when camera placement, subject orientation, or scene context changes at test time.

A further structural limitation is that scaling a single dataset, while beneficial for in-domain performance, does not address cross-domain generalization \cite{liang2022multi, taori2020measuring}. The community has largely treated generalization as an implicit consequence of scale and diversity within a fixed collection, rather than as a property to be explicitly measured across fully independent capture environments. This conflation produces an overly optimistic picture of model capability. Despite accuracies that routinely exceed $95\%$ on standard benchmarks, the same models exhibit substantial and consistent performance drops when evaluated on data collected in new environments, from new viewpoints, and under new capture conditions (see \Cref{sec:res}). Closing this gap requires datasets that are explicitly designed to impose domain shift, not merely to add variation within a shared distribution.

\begin{figure}[htbp]
  \centering
  \includegraphics[width=1.0\linewidth,trim= 20 15 15 10,clip]{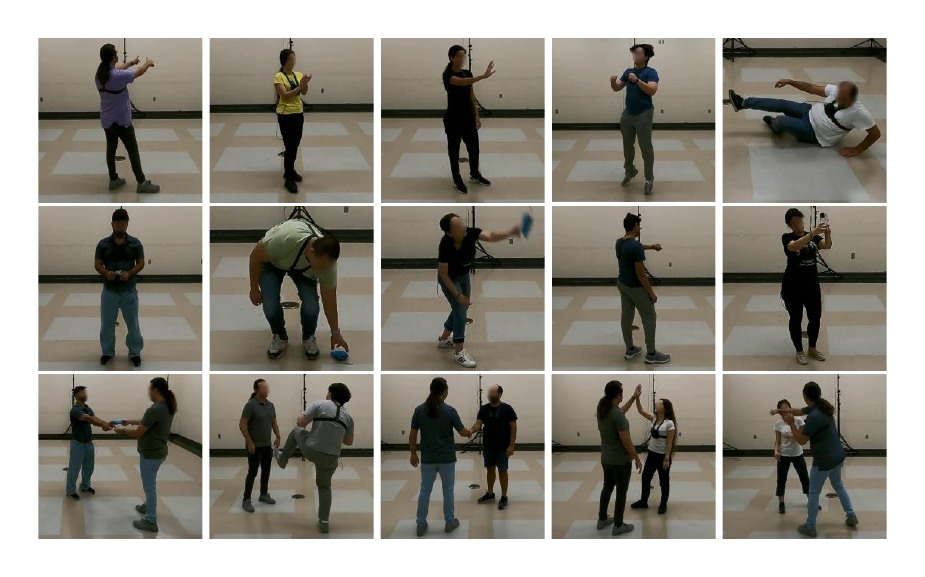}
  \caption{Overview of action categories in our dataset. Exemplar frames are organized by action type. The top row shows intransitive actions performed without objects. Chosen sample actions are thumbs up, clapping, hand waving, jumping, and falling. The middle row shows transitive actions that involve objects. Chosen sample actions are counting money, pick up, throwing, check time, and taking selfie. The bottom row shows dyadic two-person interactions. Chosen sample actions are exchange things, kicking, handshaking, high five, and punching.}
  \label{fig:aral}
\end{figure}

To directly address these limitations, we introduce ARAL RGB+D (Action Recognition in All-around Lookout)
\footnote{The dataset will be made available on GitHub upon publication: \url{https://github.com/TeCSAR-UNCC/ARAL}.}
, a surveillance-oriented dataset designed to systematically capture realistic camera perspectives, depth information, and multi-view diversity under controlled yet representative conditions. ARAL contains 139,171 video clips and 35,181,725 frames, making it the largest controlled-environment dataset of its kind, as illustrated in \Cref{fig:aral}. Each action instance is captured simultaneously by seven time-synchronized cameras at 1920$\times$1080 resolution and 60 frames per second, spanning two eye-level viewpoints and five surveillance-height viewpoints. This configuration yields frontal, angled, high-angle, and back-view recordings of every event, enabling systematic study of how viewpoint and occlusion affect recognition. The corpus covers 60 surveillance-relevant actions across two distinct physical environments, and each sample includes RGB video, monocular depth estimates, human bounding boxes with track identities, and two-dimensional pose keypoints.

Paired with the dataset, we provide a benchmark suite that probes generalization along the axes that matter most in practice. Within ARAL, we define cross-subject, cross-setup, and cross-angle evaluation splits to isolate the independent contributions of identity, scene background, and camera viewpoint to performance degradation. Beyond intra-dataset evaluation, we assess cross-dataset generalization using a symmetric transfer protocol on the 60 action classes shared between ARAL and an existing comparison benchmark: models are trained on one dataset and evaluated on the other, and then the roles are reversed, with all splits matched for comparability. This protocol closely approximates the conditions of real-world deployment, since capture hardware, scene context, subject populations, and recording locations all differ between the two collections.

Three consistent findings emerge from this analysis. First, appearance-based RGB models are relatively robust to subject identity change but degrade substantially when camera placement or scene context shifts. Second, skeleton-based methods generalize more reliably across setup changes, reflecting their reduced sensitivity to background appearance. Third, augmenting skeletal representations with depth cues improves robustness to viewpoint variation. Across all transfer conditions, every evaluated approach incurs accuracy losses, but pose-centered representations experience consistently smaller drops than appearance-centered ones. These results establish a clear and quantifiable link between modality choice and the type of domain shift encountered in deployment. Together, they demonstrate that ARAL exposes generalization deficiencies that are invisible under conventional in-distribution evaluation, and they highlight the open challenges that remain for robust action recognition in public safety applications.

The contributions of this paper are as follows:

\begin{itemize}
    \item A surveillance-oriented RGB+D dataset with seven synchronized views per instance, covering eye-level, high-angle, and back-view perspectives, recorded at high resolution and frame rate across two distinct physical environments, with comprehensive annotations including monocular depth maps, human tracks with identities, and two-dimensional pose keypoints.
    \item A comprehensive benchmark suite combining intra-dataset splits that disentangle subject, setup, and viewpoint factors with a symmetric inter-dataset transfer protocol designed to explicitly measure cross-domain generalization under realistic deployment conditions.
    \item An empirical analysis that quantifies the relationship between modality and shift type, identifies and characterizes generalization failures hidden by in-distribution accuracy, and establishes ARAL as a diagnostic resource for studying robustness in surveillance-oriented action recognition.
\end{itemize}

The remainder of this paper is organized as follows. \Cref{sec:rel} reviews related work and situates ARAL within the existing landscape. \Cref{sec:mot} outlines the motivations and design principles that guided data collection. \Cref{sec:aral} describes the ARAL dataset in detail, covering the collection process, modalities, annotation procedures, and benchmark construction. \Cref{sec:res} presents experimental results for both intra-dataset and inter-dataset evaluations, with analysis of model generalization behavior across modalities and shift types. \Cref{sec:con} concludes the paper and identifies directions for future work.

% =========================================================
% RL
% =========================================================
\section{Related Work}
\label{sec:rel}

The trajectory of action recognition research has been closely tied to the availability of curated video datasets, and understanding the limitations of existing collections is essential for motivating the design choices behind ARAL. We organize this review around three threads: RGB-based datasets, RGB+D datasets, and the emerging literature on generalization and domain shift.

\subsection{RGB-Based Action Recognition Datasets}

Early benchmarks built from online videos established the foundation of the field. UCF101 \cite{Soomro12ucf101} expanded coverage to 101 classes across 13k clips drawn from unconstrained YouTube footage. These pioneering collections offered diverse real-world content, including sports and musical performances, and captured authentic camera motion and cluttered backgrounds. ActivityNet extended the scope to roughly 20k untrimmed videos spanning more than 200 activity categories, targeting complex daily events and temporal localization tasks. The Kinetics series \cite{carreira2019short} further broadened the landscape to 400, 600, and 700 human action classes harvested from YouTube, and became the dominant pretraining resource for deep models due to its scale and class breadth.

Beyond general-purpose collections, researchers also developed domain-specific corpora. FineGym focused on gymnastics with fine-grained phase-level annotations, demonstrating the value of hierarchical labeling for capturing subtle intra-class variation within a constrained domain. These RGB benchmarks have driven substantial progress in action classification, but they share an important structural limitation: the vast majority feature frontal or near-frontal camera perspectives and everyday consumer recording contexts.

A notable attempt to address the viewpoint gap is the Surveillance Perspective Human Action Recognition (SPHAR) dataset \cite{sphar}, which aggregated 7,759 clips across 14 action classes from CCTV-style angles by compiling footage from multiple public sources. While SPHAR was an important step toward surveillance-oriented evaluation, its videos vary widely in resolution and quality, and many clips contain crowded scenes that introduce substantial noise. More fundamentally, the dataset was assembled from heterogeneous sources rather than collected under controlled and reproducible conditions, making it difficult to draw reliable conclusions about the effect of specific viewpoint or environmental factors. In general, mainstream RGB datasets have not been designed around security-relevant actions or camera configurations, leaving a persistent gap in the ability to study recognition under the occlusions, back-views, elevated angles, and restricted fields of view that are characteristic of real surveillance deployments.

\subsection{RGB+D Action Recognition Datasets}

The introduction of consumer depth sensors, most notably the Microsoft Kinect \cite{zhang2025comprehensive}, enabled a parallel line of dataset development that augments RGB video with 3D structural information. Early RGB+D benchmarks demonstrated the value of depth for human action understanding. MSR-Action3D \cite{li2010action} pioneered 3D action recognition with 567 depth sequences covering 20 gaming-oriented actions alongside skeleton joint tracks. Subsequent indoor datasets including MSR Daily Activity3D \cite{wang2012mining} and UT-Kinect \cite{xia2012view} recorded 16 and 10 action classes respectively using a single Kinect sensor, though each contained only a few hundred samples. RGBD-HuDaAct \cite{ni2011rgbd} was among the largest collections of the Kinect era, providing 1,189 synchronized color-depth clips across 12 everyday activities in a home-monitoring context. Multi-camera setups were explored in CAD-60 and CAD-120 \cite{sung2011human}, though the total number of clips remained limited.

The scale of RGB+D benchmarks advanced substantially with NTU RGB+D \cite{shahroudy2016ntu}, which assembled 56,880 video samples across 60 action classes using three synchronous Kinect v2 cameras positioned at different horizontal angles. Its expanded successor, NTU RGB+D 120 \cite{liu2019ntu}, doubled the class count to 120 and increased total sequences to 114,480, making it the most widely adopted RGB+D benchmark to date. These datasets include multiple modalities, covering RGB, depth, infrared, and 3D skeleton joints, and support cross-view and cross-subject evaluation protocols. However, even at this scale, the number of samples per class and per subject remains limited relative to the class count, and the camera configurations do not include the elevated, back-facing perspectives common in surveillance installations.

More recent efforts have pushed RGB+D collection toward naturalistic settings. Toyota Smarthome \cite{Das19toyota} contributed 16k clips of 31 daily activities recorded in actual residential environments with elderly participants. LEMMA staged complex multi-agent activities with fine-grained atomic action annotations, targeting compositional and concurrent behavior beyond the single-person paradigm. While these datasets represent meaningful progress in ecological validity, they continue to emphasize general daily behaviors such as grooming, cooking, and household chores, and include very few scenarios relevant to public safety or surveillance.

\subsection{Generalization and Domain Shift in Action Recognition}

Despite the progress driven by the datasets described above, growing evidence indicates that strong benchmark performance does not reliably predict behavior in new environments. Several studies have documented substantial accuracy drops when models trained on one dataset are evaluated on another \cite{liang2022multi, taori2020measuring, li2023mitigating}, a finding that holds across both RGB and skeleton-based methods. This fragility has been attributed to models exploiting dataset-specific biases, including background appearance, subject demographics, and camera placement, rather than learning transferable motion representations \cite{alinezhad2023understanding, danesh2023chad}.

Viewpoint shift is a particularly important but underexplored source of domain shift. Recognition from elevated or back-facing cameras removes the frontal appearance cues on which most models implicitly depend, and prior work has shown that performance degrades substantially as the angular distance from the frontal view increases \cite{yun2025analysis}. Multi-view datasets such as NTU RGB+D have enabled some study of cross-view generalization, but their camera configurations do not extend to the high-mount angles and full back-view perspectives typical of surveillance hardware.

The gap between in-distribution accuracy and out-of-distribution robustness motivates a different approach to dataset design: rather than maximizing within-domain performance metrics, a benchmark should be constructed to expose and quantify generalization failures across controlled axes of variation. ARAL is designed with this principle at its center. By capturing every action instance from seven synchronized cameras spanning eye-level, high-angle, and back-view positions across two independent physical environments, and by pairing the data with evaluation protocols that isolate viewpoint, subject identity, and scene context as independent sources of shift, ARAL provides a platform for measuring generalization in a way that existing benchmarks do not support. Furthermore, by focusing exclusively on surveillance-relevant actions and excluding the quotidian behaviors that dominate prior collections, ARAL addresses the domain specificity gap that has limited the applicability of existing resources to public safety applications.

% =========================================================
% Motivation
% =========================================================

\section{Motivation and Considerations}
\label{sec:mot}

\subsection{Motivation}

Despite significant progress in human action recognition, a persistent gap remains in the availability of large-scale datasets specifically designed for surveillance-oriented tasks. While benchmarks such as NTU RGB+D \cite{shahroudy2016ntu} and NTU RGB+D 120 \cite{liu2019ntu} have enabled advances in multi-modal and skeleton-based recognition, they were not developed with the core requirements of surveillance deployment in mind. This gap is not merely one of scale or class coverage; it is structural. Existing datasets do not reflect the camera configurations, viewpoint distributions, or action repertoires that characterize real-world surveillance environments, and as a result, models trained and evaluated on them inherit blind spots that only become visible when those models are deployed in the field.

Surveillance applications demand data that reflects the complexity of operational environments, including variable camera heights and angles, subjects acting at a distance, and actions viewed from non-frontal perspectives. Most existing benchmarks fall short on one or more of these dimensions. NTU RGB+D, for instance, captures actions from fixed side and frontal positions and provides no coverage of back-view or high-angle perspectives. This is a consequential omission, since the back view is one of the most frequently encountered perspectives in operational surveillance footage, yet it removes the frontal body motion cues on which most recognition models implicitly depend \cite{yun2025analysis}. Additionally, surveillance applications benefit directly from synchronized multi-view recordings of each action instance \cite{pazho2023ancilia}, since synchronization enables researchers to study viewpoint-invariant representations by correlating visual features across perspectives of the same temporal event. Most existing datasets either provide unaligned multi-camera footage or lack per-action temporal synchronization entirely, limiting their utility for cross-angle learning. ARAL addresses this gap by recording every action instance simultaneously from seven time-synchronized cameras spanning eye-level, high-angle, and back-view perspectives.

A second core motivation behind ARAL is to enable rigorous cross-dataset benchmarking, an under-explored but increasingly critical evaluation paradigm \cite{liang2022multi, taori2020measuring}. Standard generalization protocols such as cross-subject and cross-setup splits assess a model's ability to adapt to new identities or spatial configurations, but they operate entirely within a single dataset and a single data distribution. Cross-dataset evaluation places models in contact with entirely different environmental conditions, subject demographics, sensor configurations, and contextual distributions, providing a far more demanding and realistic test of generalization capacity. This evaluation mode is particularly important for public safety applications, where operational data is rarely drawn from the same source as the training set. The current scarcity of structurally compatible datasets has made such evaluations difficult to conduct systematically. ARAL is designed with this goal in mind: by aligning with NTU RGB+D 120 in terms of modality, scale, and action granularity while differing substantially in viewpoint coverage, environmental context, and recording conditions, ARAL enables a new axis of benchmarking that directly probes cross-domain robustness.

This form of evaluation surfaces failures that conventional in-dataset protocols cannot detect. A model that performs well under cross-subject testing may nonetheless fail to generalize to data collected under different camera configurations, lighting conditions, or scene backgrounds. Cross-dataset evaluation therefore provides complementary and qualitatively different insights into generalization. This concern is recognized not only in academic literature but also in emerging AI governance frameworks. Standards such as ISO/IEC 23894 on AI risk management and ISO/IEC 42001 on AI management systems \cite{ISOIEC42001-2023} explicitly identify generalization under domain shift and data drift as critical risk dimensions in model deployment. However, these frameworks remain largely qualitative: they identify the problem without defining concrete, measurable criteria for evaluating or ensuring generalizability in practice. ARAL and its accompanying benchmark protocols are a step toward filling that methodological gap with empirical, reproducible evidence.

A common assumption in the field is that increasing the number of subjects, sessions, or recording setups within a single dataset will inherently improve model robustness. Empirical evidence challenges this assumption \cite{noghre2025survey}. Scaling within a fixed distribution yields only marginal improvements when models are subsequently exposed to distribution shifts across domains. Even well-structured and widely adopted benchmarks such as NTU RGB+D and NTU RGB+D 120 exhibit consistent generalization failures under cross-dataset and real-world conditions \cite{pazho2023ancilia}. This pattern is consistent with broader findings in deep learning: neural networks tend to overfit to the statistical regularities of their source distribution regardless of training scale, and performance degrades predictably on out-of-distribution data. These findings point to a fundamental problem with equating dataset size with generalization capacity. Addressing the problem requires not only larger and more diverse collections but also structured cross-domain evaluation practices and quantitative indicators of generalizability. ARAL is designed to serve both purposes.

\subsection{Considerations}

To ensure the reliability, representativeness, and ethical integrity of the ARAL dataset, deliberate decisions were made across camera design, actor recruitment, annotation, and data governance.

\subsubsection{Camera Setup and Synchronization}

All camera configurations were carefully designed and calibrated prior to data collection to ensure spatial and temporal reproducibility across sessions. The positions of the seven cameras, including their heights, angles, and distances from the recording area, remained fixed throughout all recording sessions to preserve the intended viewpoint diversity for each action instance. Temporal synchronization was maintained across all seven streams to support multi-view analysis and cross-angle learning. The placement strategy was devised to reflect realistic surveillance installation practices, balancing coverage of operationally relevant viewpoints with the need to avoid geometric misalignment between concurrent views.

\subsubsection{Actor Recruitment and Training}

Actors were recruited from individuals with familiarity with the domain of computer vision and behavioral research, including those with backgrounds in academic fields relevant to human movement or safety. This deliberate selection ensured that performances, while staged, remained as close as possible to the natural human actions typically observed in surveillance contexts. Prior to recording, each actor completed a guided preparation process covering the target actions, with emphasis on consistent, realistic, and safe execution. Actors were instructed to perform each action naturally and without exaggeration or abstraction, and all movements were conducted under controlled conditions within the recording environment to ensure participant safety.

\subsubsection{Annotation Protocol}

Labeling was conducted by a dedicated team following a structured multi-phase pipeline designed to ensure accuracy and consistency across the full dataset. Before the main annotation effort, all labelers completed a formal training process that included detailed instruction on labeling criteria, supervised practice on sample videos, and a qualification phase in which their outputs were compared against a reference standard. This process established shared labeling conventions and resolved ambiguities in edge cases before they could propagate through the full annotation effort. Labelers were required to meet strict spatial and temporal accuracy criteria throughout. All videos were independently labeled by two annotators, and the resulting labels were cross-verified to identify and resolve inconsistencies. A subsequent quality control phase involved random sampling and manual review of a representative subset of videos to verify annotation integrity at the dataset level.

\subsubsection{Data Governance and Ethics}

All data were managed in accordance with established privacy and security standards. Actors provided informed consent for data use under conditions defined by the research protocol, and appropriate mechanisms for data storage, transfer, and access control were established to safeguard the dataset throughout its creation and distribution. The project received Institutional Review Board (IRB) approval, confirming that all procedures, including actor involvement, recording practices, and data handling, comply with applicable research ethics standards.

% =========================================================
% Dataset
% =========================================================
\section{ARAL Dataset and Statistics}
\label{sec:aral}

\subsection{Data Collection}

\begin{figure}[htbp]
  \centering
  \includegraphics[width=1.0\linewidth,,trim= 20 15 15 10,clip]{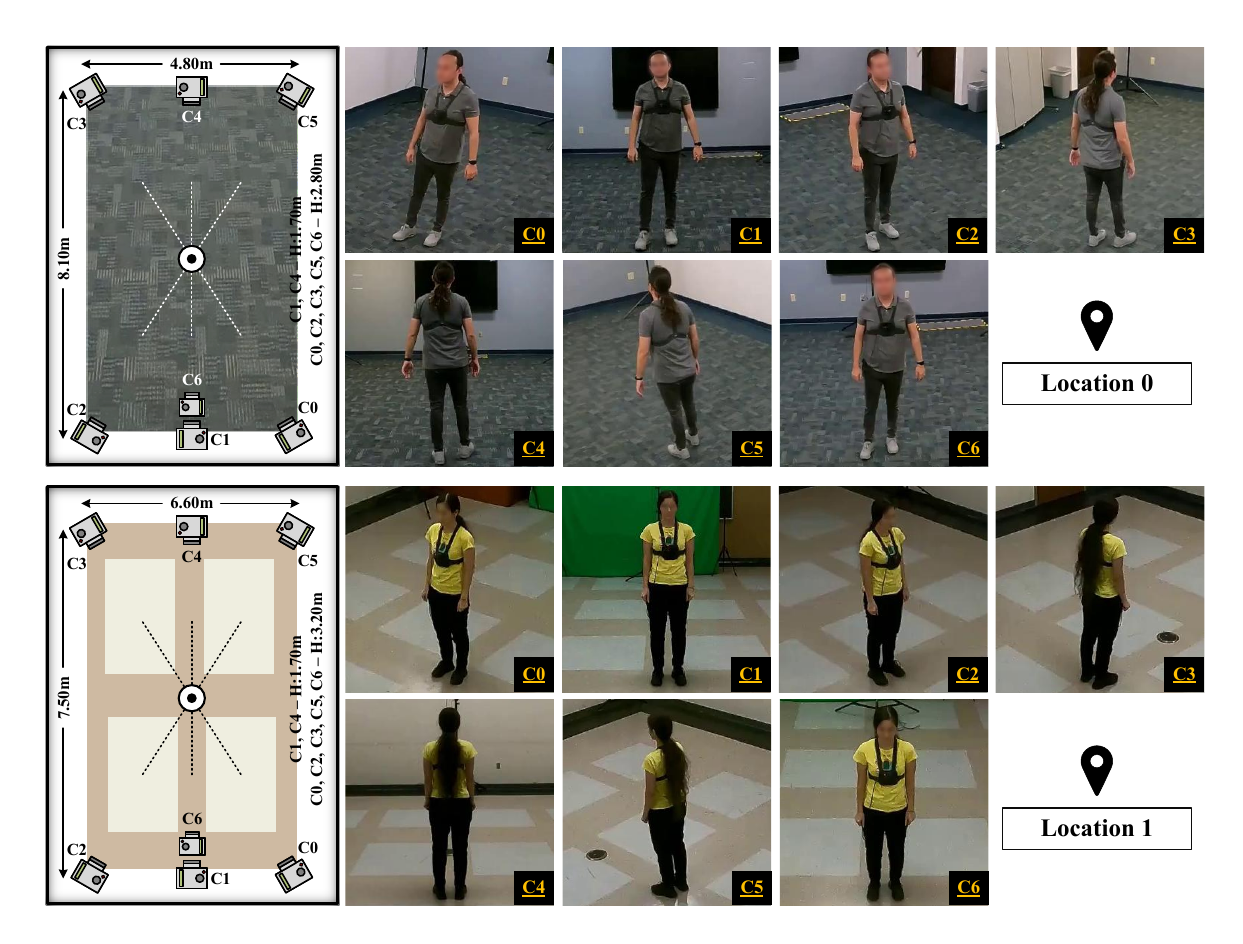}
  \caption{Camera setups and positions at the two ARAL recording locations. Seven cameras were used in total: C1 and C4 were positioned at eye level, and the remaining five cameras were mounted at surveillance height.}
  \label{fig:map}
\end{figure}

The ARAL dataset was recorded at a resolution of 1920$\times$1080 pixels and 60 frames per second using seven time-synchronized cameras. Two cameras were positioned at eye level, approximately 170 cm, reflecting the average standing height of an adult in the United States. The remaining five cameras were mounted at heights representative of wall-installed surveillance hardware. The spatial configuration of all seven cameras is illustrated in \Cref{fig:map}.

The ARAL dataset comprises 60 action classes organized into three semantic groups: 17 intransitive actions performed without objects, 26 transitive actions involving human-object interaction, and 17 dyadic actions involving two-person interaction. This interaction-level taxonomy mirrors the structure of widely used benchmarks and facilitates direct comparison. A complete list of action classes is provided in \Cref{tab:aral_categories_rows}.

This multi-camera arrangement ensures that every action instance is captured simultaneously from multiple distinct viewpoints, directly addressing a structural limitation of prior benchmarks such as NTU RGB+D \cite{shahroudy2016ntu} and NTU RGB+D 120 \cite{liu2019ntu}, which lack rear-view and high-angle perspectives despite their prevalence in operational surveillance systems. The strategic placement of cameras in ARAL, spanning frontal, angled, high-angle, and back-view positions, enables a more complete and operationally representative coverage of human actions across viewpoints.

We recruited 11 actors from diverse demographic backgrounds to improve dataset diversity, including 7 men and 4 women across four ethnicities. Participants ranged in age from 20 to 50 years, in height from 5$'$2$''$ to 6$'$2$''$, and in weight from 115 to 250 lbs. Although ARAL includes fewer actors than large unconstrained surveillance collections, its controlled design enables denser and more balanced per-action coverage. Recording each action repeatedly across seven synchronized viewpoints, including back-view and high-angle perspectives, yields richer per-action detail than wild datasets in which actions are often sparse, unevenly distributed, or partially visible. This design allows models to learn fine-grained action patterns at both the pixel and pose levels while reducing the class imbalance and viewpoint gaps that are common in uncontrolled surveillance footage. The dataset was recorded in two physically distinct locations with different environmental conditions, providing the setup diversity necessary for domain shift evaluation.

\begin{table}[htbp]
\centering
\caption{ARAL action categories using a computer-vision interaction split. \textit{Intransitive} (self-only; 17 classes), \textit{Transitive} (human–object; 26), and \textit{Dyadic} (human–human; 17). Each row lists all actions in that category.}
\label{tab:aral_categories_rows}
\setlength{\tabcolsep}{6pt}
\begin{tabularx}{\linewidth}{@{}l >{\raggedright\arraybackslash}X@{}}
\toprule\toprule
\textbf{Intransitive (17)} &
sitting down \textbullet\; standing up (from sitting position) \textbullet\; clapping \textbullet\; hand waving \textbullet\; hopping (one foot jumping) \textbullet\; jump up \textbullet\; cross hands in front (say stop) \textbullet\; falling \textbullet\; touch head (headache) \textbullet\; nausea or vomiting condition \textbullet\; hands up (both hands) \textbullet\; touch back (backache) \textbullet\; running on the spot \textbullet\; hush (quiet) \textbullet\; pointing to something with finger \textbullet\; thumb up \textbullet\; thumb down \\
\midrule
\textbf{Transitive (26)} &
drink water \textbullet\; eat meal/snack \textbullet\; drop \textbullet\; pick up \textbullet\; throw \textbullet\; wear jacket \textbullet\; take off jacket \textbullet\; wear on glasses \textbullet\; take off glasses \textbullet\; put on a hat/cap \textbullet\; take off a hat/cap \textbullet\; kicking something \textbullet\; reach into pocket \textbullet\; make a phone call/answer phone \textbullet\; playing with phone/tablet \textbullet\; taking a selfie \textbullet\; check time (from watch) \textbullet\; put on headphone \textbullet\; take off headphone \textbullet\; counting money \textbullet\; open bottle \textbullet\; put on bag \textbullet\; take off bag \textbullet\; put something into a bag \textbullet\; take something out of a bag \textbullet\; move heavy objects \\
\midrule
\textbf{Dyadic (17)} &
punching/slapping other person \textbullet\; grab other person's stuff \textbullet\; kicking other person \textbullet\; step on foot \textbullet\; pushing other person \textbullet\; high-five \textbullet\; pat on back of other person \textbullet\; carry something with other person \textbullet\; giving something to other person \textbullet\; take a photo of other person \textbullet\; handshaking \textbullet\; walking towards each other \textbullet\; walking apart from each other \textbullet\; hit other person with something \textbullet\; exchange things with other person \textbullet\; knock over other person (hit with body) \textbullet\; finger guessing game (playing rock-paper-scissors) \\
\bottomrule\bottomrule
\end{tabularx}
\end{table}

The 60 classes were selected to reflect activities that are directly relevant to surveillance and public safety contexts, explicitly excluding actions such as brushing teeth or cooking that are common in daily-activity datasets but carry little operational significance for security monitoring. Crucially, all 60 classes are a subset of the NTU RGB+D 120 taxonomy \cite{liu2019ntu}, enabling the symmetric cross-dataset transfer protocol described in \Cref{sec:subntu}.

\subsection{Modalities and Extraction Methods}

\begin{figure}[htbp]
  \centering
  \includegraphics[width=1.0\linewidth,,trim= 20 15 15 10,clip]{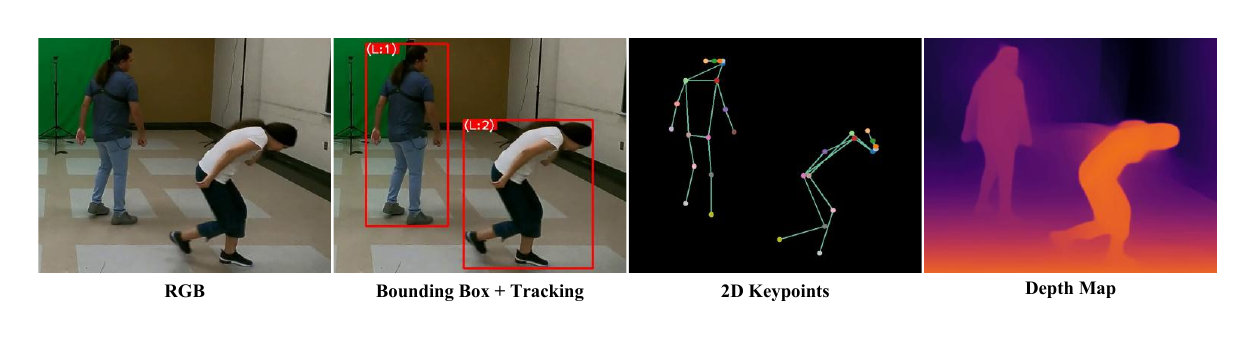}
  \caption{Visualization of the four modalities provided in ARAL (left to right): RGB frame, object detections with bounding boxes and temporal tracking identities, 2D skeletal keypoints, and the corresponding depth map. Fusing the 2D keypoints with their depth values yields 2.5D keypoints.}
  \label{fig:camera_position}
\end{figure}

ARAL provides four complementary modalities for each recorded instance: RGB video at 1920$\times$1080 resolution and 60 fps, per-frame depth maps at the same resolution, human bounding boxes with temporal tracking identities, and two-dimensional pose keypoints. These modalities are visualized in \Cref{fig:camera_position}.

ARAL provides RGB video with monocularly estimated depth maps, rather than sensor-captured depth. Depth maps were extracted using Depth Anything V2 \cite{depthanything} and this choice reflects a deliberate design decision grounded in deployment reality. The vast majority of installed CCTV infrastructure relies on standard RGB cameras, making large-scale active depth sensor deployment impractical for real surveillance systems. Monocular depth estimation allows ARAL to provide spatially rich 3D cues while remaining consistent with the sensor constraints of operational environments. Although algorithmically derived depth estimates may introduce pipeline errors relative to sensor-captured ground truth, they more accurately represent the conditions under which deployable AI surveillance systems must operate, and they will improve in quality as estimation models continue to advance.

Human bounding boxes were extracted using YOLO \cite{yolov8_ultralytics}, with ByteTrack \cite{zhang2022bytetrack} applied for subject tracking and persistent person identity assignment across frames. Two-dimensional pose keypoints in the COCO17 format were subsequently estimated from the tracked bounding boxes using HRNet \cite{sun2019deep}. All algorithmically extracted annotations were then passed through a semi-automated verification pipeline in which human annotators reviewed and corrected the outputs, resolving discrepancies in bounding boxes, identities, and keypoint placements. By fusing the estimated 2D keypoints with their corresponding depth values, we further derive 2.5D keypoints that encode approximate three-dimensional joint positions without requiring a calibrated active depth sensor. This pipeline preserves the efficiency and scalability of automated extraction while ensuring label quality through targeted human oversight.

\subsection{Statistics}

As summarized in \Cref{tab:bigstatus}, ARAL contains 139,171 videos and 35,181,725 frames, making it the largest controlled-environment RGB+D action recognition dataset of its kind. The following paragraphs place these figures in context relative to existing benchmarks.

\paragraph{Scale}
ARAL provides substantially more training signal than existing controlled benchmarks. In video count, ARAL is $2.45\times$ NTU RGB+D (56,880) and $1.22\times$ NTU RGB+D 120 (114,480). In frame count, ARAL offers $7.36\times$ the temporal coverage of NTU RGB+D (4,780,958 frames) and $4.31\times$ that of NTU RGB+D 120 (8,154,021 frames). The margin widens considerably against mid-scale and smaller benchmarks: ARAL contains $8.64\times$ more videos than Toyota Smarthome (16,115), $20.3\times$ more than Act4 (6,844), $36.5\times$ more than Multiview3DEvent (3,815), and more than two orders of magnitude more than PKU-MMD (1,076) and PHSPD (1,061).

\paragraph{Viewpoint Diversity}
ARAL's seven synchronized viewpoints constitute the widest multi-view configuration among the datasets listed in \Cref{tab:bigstatus}. Prior multi-view benchmarks typically provide two to five views: Multiview3DEvent offers two, Northwestern-UCLA, NTU RGB+D, and PKU-MMD provide three, and UWA3D and UWA3DII offer four to five. The broader viewpoint spread in ARAL enables more demanding cross-angle evaluation protocols and places stronger pressure on viewpoint-invariant representations.

\begin{table}[htbp]
\centering
\caption{Comparison of the proposed ARAL dataset and some of the other publicly available datasets for 3D action recognition.}
\label{tab:bigstatus}

\footnotesize
\setlength{\tabcolsep}{3pt}
\renewcommand{\arraystretch}{1.15}

\begin{tabularx}{\linewidth}{@{}
>{\raggedright\arraybackslash}p{0.19\linewidth}
>{\raggedleft\arraybackslash}p{0.09\linewidth}
>{\raggedleft\arraybackslash}p{0.11\linewidth}
>{\centering\arraybackslash}p{0.07\linewidth}
>{\centering\arraybackslash}p{0.08\linewidth}
>{\centering\arraybackslash}p{0.07\linewidth}
>{\centering\arraybackslash}p{0.09\linewidth}
>{\raggedright\arraybackslash}X
@{}}

\toprule
Dataset & Videos & Frames & Classes & Views & Subject & Bkgd & Modalities \\
\midrule

MSR-Action 3D \cite{li2010action} & 567 & 23,797 & 20 & 1 & 10 & 1 & D+KPT \\
RGBD-HuDaAct \cite{ni2011rgbd} & 1,189 & $\sim$5,000,000 & 13 & 1 & 30 & 1 & RGB+D \\
MSRDailyActivity \cite{wang2012mining} & 320 & -- & 16 & 1 & 10 & 1 & RGB+D+KPT \\
Act4 \cite{cheng2012human} & 6,844 & 3,672,000 & 14 & 4 & 24 & 1 & RGB+D \\
UTKinect \cite{xia2012view} & 200 & 6,220 & 10 & 1 & 10 & 1 & RGB+D+KPT \\
% 3DActionPairs \cite{oreifej2013hon4d}
% & 360 & -- & 12 & 1 & 10 & 1 & RGB+D+KPT \\
CAD-120 \cite{sung2011human} & 120 & -- & 20 & 1 & 4 & 5 & RGB+D+KPT \\
DML-SmartAction \cite{amiri2013non} & 932 & -- & 12 & 3 & 18 & 1 & RGB+D \\
Multiview3DEvent \cite{wei2013modeling} & 3,815 & 383,036 & 8 & 2 & 8 & 2 & RGB+D+KPT \\
Northwestern-UCLA \cite{wang2014cross} & 1,475 & -- & 10 & 3 & 10 & 1 & RGB+D+KPT \\
UWA3D Multiview \cite{rahmani2014hopc} & $\sim$900 & -- & 30 & 5 & 10 & 1 & RGB+D+KPT \\
OfficeActivity \cite{wang20143d} & 1,180 & -- & 20 & 3 & 10 & 2 & RGB+D \\
UTD-MHAD \cite{chen2015utd} & 861 & -- & 27 & 1 & 8 & 1 & RGB+D+KPT+IR \\
UWA3D Multiview II \cite{rahmani2016histogram} & 1,075 & -- & 30 & 4 & 10 & 1 & RGB+D+KPT \\
M$^2$I \cite{xu2015multi} & 1,760 & -- & 22 & 2 & 22 & 1 & RGB+D+KPT \\
NTU RGB+D \cite{shahroudy2016ntu} & 56,880 & 4,780,958 & 60 & 3 & 40 & 17 & RGB+D+KPT \\
SYSU 3DHOI \cite{hu2015jointly} & 480 & -- & 12 & 1 & 40 & 1 & RGB+D+KPT \\
PKU-MMD \cite{Liu17pku} & 1,076 & 5,312,580 & 51 & 3 & 66 & 1 & RGB+D+KPT+IR \\
NTU RGB+D 120 \cite{liu2019ntu} & 114,480 & 8,154,021 & 120 & 3 & 106 & 32 & RGB+D+KPT \\
Toyota Smarthome \cite{Das19toyota} & 16,115 & -- & 31 & 1 & 18 & 7 & RGB+D+KPT \\
PHSPD \cite{zou2020polarization} & 1,061 & 282,112 & 18 & 4 & 12 & 1 & RGB+D+KPT+IR \\

\midrule

\textbf{ARAL RGB+D}
& \textbf{139,171}
& \textbf{35,181,725}
& \textbf{60}
& \textbf{7}
& \textbf{11}
& \textbf{2}
& \textbf{RGB+D+KPT} \\

\bottomrule
\end{tabularx}

\end{table}

\paragraph{Resolution and Sensing.}
ARAL provides 1080p video with synchronized depth maps and skeletal annotations, matching the sensing fidelity of modern high-resolution benchmarks such as NTU RGB+D and PKU-MMD while exceeding the legacy $640\times480$ resolution of earlier collections.

\begin{figure}[htbp]
  \centering
  \includegraphics[width=\linewidth]{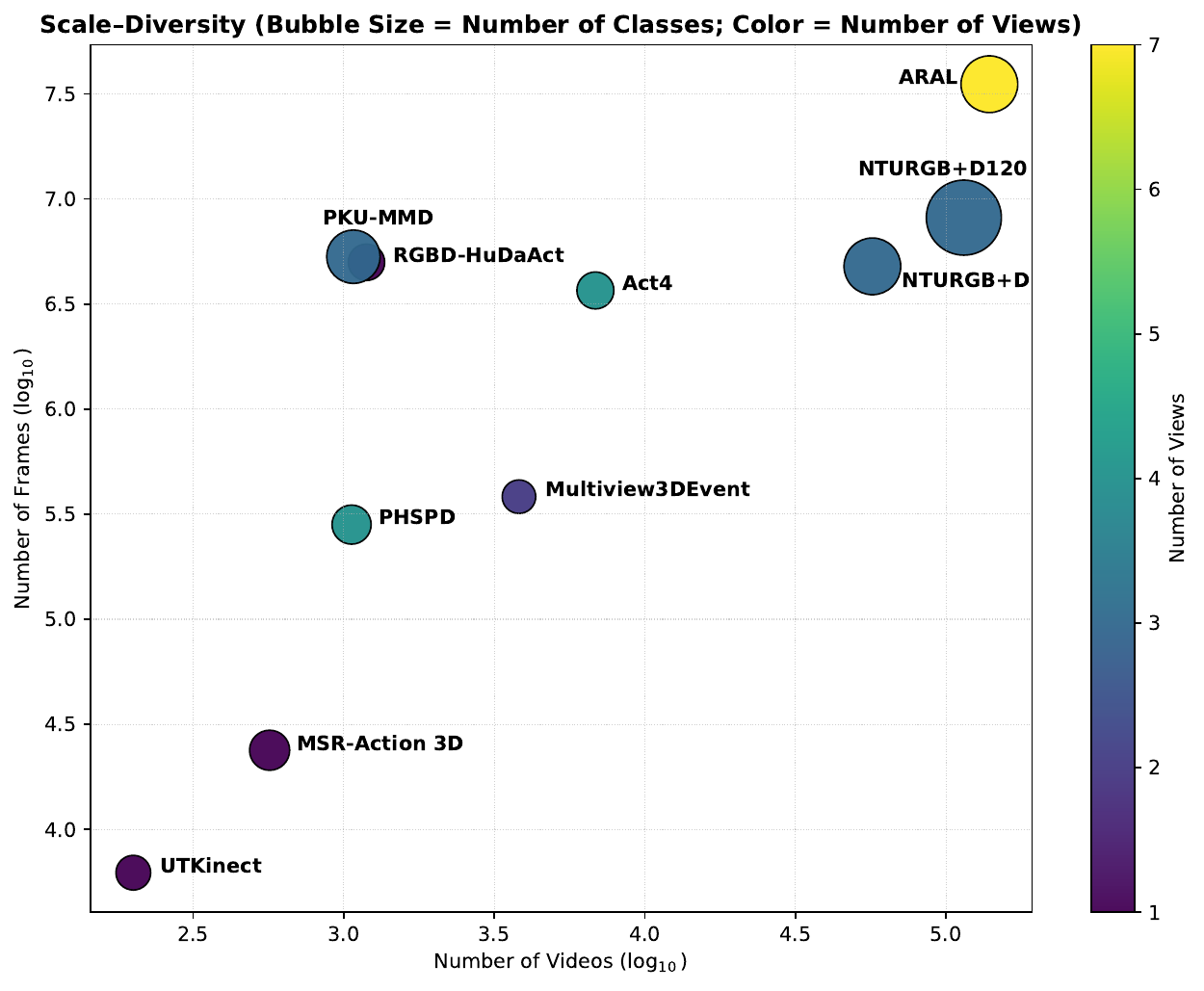}
  \caption{Scale-diversity comparison of ARAL against existing action recognition datasets. ARAL occupies the upper-right frontier, reflecting its combined advantage in video volume and viewpoint breadth.}
  \label{fig:stat_bub}
\end{figure}

Overall, ARAL advances the RGB+D benchmark landscape by simultaneously pushing on scale, viewpoint breadth, and sensing fidelity. Its position in the upper-right region of the scale-diversity plot in \Cref{fig:stat_bub} illustrates this combined advantage visually, extending the frontier beyond established datasets including NTU RGB+D, NTU RGB+D 120, PKU-MMD, and Toyota Smarthome.

\subsection{Benchmark Protocols}

\subsubsection{Intra-Dataset Evaluation}

The intra-dataset benchmark measures robustness to controlled, within-distribution shifts while holding the label space, collection protocol, and annotation style fixed. Three evaluation splits are defined, each isolating a distinct factor of variation.

\textbf{Cross-Subject.} To assess generalization across subject identity, six actors are assigned to the training set and the remaining five to the test set, following the protocol established in \cite{shahroudy2016ntu, liu2019ntu}. This split isolates the effect of unseen body proportions, movement styles, and demographic variation.

\textbf{Cross-Setup.} To evaluate generalization across recording environments, data from the second recording location is used for training and data from the first location is reserved for testing. This split primarily captures changes in scene background, room layout, lighting, and location-specific visual context. Unlike prior protocols that broadly combine multiple sources of variation under a single setup split, ARAL separately defines a dedicated cross-angle protocol to more directly evaluate viewpoint and camera-elevation changes. Because the two recording locations differ slightly in physical dimensions and surveillance-camera mounting height, the cross-setup split should be interpreted as a background-dominant environment shift rather than a perfectly isolated background-only shift.

\textbf{Cross-Angle.} To assess robustness to camera viewpoint change, data captured from the five surveillance-height cameras is used for training, and data from the two eye-level cameras is reserved for testing. This split directly probes a model's ability to generalize across the elevation change that is ubiquitous in the transition from a controlled lab environment to an operational surveillance installation.

\subsubsection{Inter-Dataset Evaluation}
\label{sec:subntu}

The inter-dataset benchmark measures out-of-domain generalization under matched action semantics, providing the most demanding and deployment-relevant evaluation in the ARAL suite. All experiments use the 60 action classes shared between ARAL and NTU RGB+D 120 \cite{liu2019ntu}. Because the ARAL label set is a subset of the NTU RGB+D 120 taxonomy, we construct a matched NTU subset, denoted Sub-NTU, comprising exactly these 60 classes. Training and evaluation follow a symmetric bidirectional protocol: models are trained on ARAL and evaluated on Sub-NTU, and then trained on Sub-NTU and evaluated on ARAL. Splits are paired by type across datasets, matching cross-subject to cross-subject and cross-setup to cross-setup, to enable a controlled comparison without cross-split leakage. This protocol closely approximates real-world deployment conditions, since the two datasets differ in recording hardware, physical environments, subject populations, and camera configurations, imposing genuine domain shift rather than variation within a shared distribution.

% =========================================================
% Result
% =========================================================
\section{Experimental Results}
\label{sec:res}

To demonstrate ARAL's diagnostic value, we benchmark a diverse set of architectures spanning complementary modalities and design philosophies. TimeSformer \cite{bertasius2021space} performs spatiotemporal self-attention with divided temporal and spatial attention heads. $\pi$-ViT \cite{reilly2024just} injects pose priors into a base transformer through training-only 2D and 3D skeleton-induction modules. ViFi-CLIP \cite{rasheed2023fine} adapts CLIP to video by combining per-frame encoding, temporal pooling, and contrastive text alignment. ST-GCN++ \cite{duan2022pyskl} learns the graph topology using multi-branch temporal convolutions. ProtoGCN \cite{Liu_2025_CVPR} reconstructs motion topologies from learnable prototypes with contrastive refinement. SkateFormer \cite{do2024skateformer} applies relation-partitioned self-attention over joints and frames. PoseConv3D \cite{Duan22skel6} converts 2D pose sequences into volumetric heatmap representations for 3D CNN classification. Together, these models provide broad coverage of appearance-based and geometry-based paradigms, enabling a principled analysis of how modality choice interacts with different types of domain shift.

\subsection{Intra-Dataset Evaluation}

Intra-dataset evaluation on ARAL, presented in \Cref{tab:intra_dataset_eval}, isolates the kinds of distribution shift that arise within a fixed collection protocol and annotation scheme, allowing performance differences to be attributed to specific and controlled nuisance factors. This directly tests the first contribution of this work: a benchmark with splits designed to disentangle subject identity, scene background, and camera viewpoint as independent sources of variation.

\begin{table}[htbp]
  \centering
  \caption{Intra-Dataset Evaluation (Top-1)}
  \label{tab:intra_dataset_eval}
  \begin{tabular}{l l r r r}
    \toprule
    \toprule
    Method & Modality & xSubject & xSetup & xAngle \\
    \midrule
    ViFi-CLIP \cite{rasheed2023fine}     & Pixel              & 87.55 & 67.46 & 93.07 \\
    TimeSformer \cite{bertasius2021space}    & Pixel              & 89.34 & 76.64 & 93.26 \\
    PoseConv3D \cite{Duan22skel6}     & 2D Joint           & 86.96 & 90.97 & 93.09 \\
    STGCN++ \cite{duan2022pyskl}        & 2D Joint           & 82.32 & 86.46 & 87.35 \\
    SkateFormer \cite{do2024skateformer}    & 2.5D Joint         & 85.77 & 85.39 & 87.91 \\
    ProtoGCN \cite{Liu_2025_CVPR}       & 2.5D Joint         & 82.95 & 86.73 & 95.83 \\
    $\pi$-ViT \cite{reilly2024just}         & Pixel + 2D Joint   & 79.50 & 55.00 & 85.75 \\
    $\pi$-ViT \cite{reilly2024just}         & Pixel + 2.5D Joint & 81.31 & 46.24 & 85.79 \\
    \bottomrule
    \bottomrule
  \end{tabular}
\end{table}

Three patterns emerge clearly from these results, and together they establish the modality-shift correspondence claimed in the abstract and introduction.

Pixel-based transformers achieve the strongest generalization across subject identity. TimeSformer \cite{bertasius2021space} reaches 89.34\% Top-1 on the cross-subject split, compared to 87.55\% for ViFi-CLIP \cite{rasheed2023fine}, indicating that high-capacity spatiotemporal attention benefits from rich appearance and background context when subject identity is the primary source of variation. This confirms that appearance-based representations carry discriminative information that is relatively stable across individuals under fixed camera conditions.

Skeleton-based models are markedly more resilient to background and scene change. PoseConv3D \cite{Duan22skel6} attains 90.97\% on the cross-setup split, outperforming both pixel-based baselines by more than 14 percentage points. This result demonstrates that geometry-centric representations successfully discard the background and sensor variation that accumulates across recording environments, validating the hypothesis that pose-centered models are better suited to setup-level domain shift.

Viewpoint robustness is most effectively addressed by incorporating depth information. ProtoGCN \cite{Liu_2025_CVPR} operating on 2.5D joints reaches 95.83\% on the cross-angle split, surpassing the best pixel-based model by approximately 2.6 percentage points. This is consistent with the intuition that partial three-dimensional structure reduces sensitivity to the elevation and perspective changes that characterize the transition from eye-level to surveillance-height camera placement, a shift that is central to ARAL's design and directly relevant to real-world deployment.

Taken together, these intra-dataset results establish a clear and quantifiable modality-shift correspondence: appearance-based representations are most robust to identity variation, two-dimensional skeletal representations are most robust to background and setup change, and 2.5D representations with depth augmentation are most robust to viewpoint change. This finding is not merely an empirical observation about the specific methods tested; it reveals a structural relationship between representation type and the nature of the domain shift encountered, a relationship that existing benchmarks without controlled viewpoint and setup splits cannot expose.

Current instances of $\pi$-ViT that fuse pixels with 2D or 2.5D joints have not yet matched the strongest single-modality baselines. Rather than reflecting a fundamental limitation of multi-modal fusion, this result highlights the absence of shift-aware fusion strategies in existing architectures. ARAL's fine-grained split structure provides the evaluation infrastructure needed to develop and validate such strategies: it exposes the complementary strengths of each modality under each shift type, and it motivates fusion approaches that explicitly model which representation to privilege under which deployment condition.

\subsection{Inter-Dataset Evaluation}
\label{sec:inter}

The inter-dataset benchmark addresses the core generalization claim of this paper: that high in-distribution accuracy systematically overstates real-world robustness, and that cross-dataset evaluation under matched semantics is necessary to expose this gap. As established in \Cref{sec:subntu}, all experiments use the 60 action classes shared between ARAL and Sub-NTU, and training and evaluation follow a symmetric bidirectional protocol pairing equivalent split types across datasets.

To establish strong in-domain reference points, we first train and test all methods on Sub-NTU. As shown in \Cref{tab:subntu}, all methods exceed 92\% Top-1 on at least one split, and both pixel transformers and skeleton-based models cluster tightly in the 92 to 96\% range across cross-subject and cross-setup splits. These figures are consistent with the near-ceiling accuracies that have led to the widespread perception that action recognition on standard benchmarks is largely a solved problem. The inter-dataset transfer results directly challenge that perception.

\begin{table}[htbp]
  \centering
  \caption{Sub-NTU evaluation results (Top-1). In this evaluation, we choose the 60 overlapping classes with ARAL from NTURGB+D120 \cite{liu2019ntu} and evaluate the methods on this subset.}
  \label{tab:subntu}
    \begin{tabular}{l l r r}
      \toprule \toprule
      Method & Modalities & xSubject & xSetup \\
      \midrule
      ViFi-CLIP \cite{rasheed2023fine}   & Pixel               & 95.93 & 95.71 \\
      TimeSformer \cite{bertasius2021space}     & Pixel               & 95.61 & 95.58 \\
      PoseConv3D \cite{Duan22skel6}             & 2D Joint            & 93.79 & 95.73 \\
      STGCN++ \cite{duan2022pyskl}              & 2D Joint            & 92.17 & 94.29 \\
      SkateFormer \cite{do2024skateformer}      & 2.5D Joint          & 93.28 & 92.89 \\
      ProtoGCN \cite{Liu_2025_CVPR}             & 2.5D Joint          & 92.35 & 94.99 \\
      $\pi$-ViT \cite{reilly2024just}           & Pixel + 2D Joint    & 87.19 & 88.60 \\
      $\pi$-ViT \cite{reilly2024just}           & Pixel + 2.5D Joint  & 92.48 & 91.58 \\
      \bottomrule
      \bottomrule
    \end{tabular}
\end{table}

Two consistent and cross-modality patterns emerge from \Cref{tab:inter}, and both reinforce the generalization claims made in the introduction and abstract.

\begin{table}[htbp]
  \centering
  \caption{Inter-Dataset Evaluation (Top-1)}
  \label{tab:inter}
    \begin{tabular}{l l r r r r}
      \toprule \toprule
      \multicolumn{2}{c}{} & \multicolumn{2}{c}{ARAL$\rightarrow$Sub\mbox{-}NTU} & \multicolumn{2}{c}{Sub\mbox{-}NTU$\rightarrow$ARAL} \\
      \cmidrule(lr){3-4}\cmidrule(l){5-6}
      Method & Modality & xSubject & xSetup & xSubject & xSetup \\
      \midrule
      ViFi\mbox{-}CLIP \cite{rasheed2023fine}   & Pixel               & 21.36 & 22.91 & 45.61 & 45.71 \\
      TimeSformer \cite{bertasius2021space}     & Pixel               & 36.77 & 29.33 & 41.17 & 46.43 \\
      PoseConv3D \cite{Duan22skel6}             & 2D Joint            & 61.00 & 67.22 & 60.92 & 63.56 \\
      STGCN++ \cite{duan2022pyskl}              & 2D Joint            & 44.59 & 51.84 & 44.22 & 40.88 \\
      SkateFormer \cite{do2024skateformer}      & 2.5D Joint          & 62.07 & 63.58 & 49.28 & 44.66 \\
      ProtoGCN \cite{Liu_2025_CVPR}             & 2.5D Joint          & 41.74 & 46.74 & 44.92 & 46.36 \\
      $\pi$-ViT \cite{reilly2024just}           & Pixel + 2D Joint    & 21.17 & 33.13 & 31.97 & 22.20 \\
      $\pi$-ViT \cite{reilly2024just}           & Pixel + 2.5D Joint  & 22.04 & 18.93 & 37.46 & 18.16 \\
      \bottomrule \bottomrule
    \end{tabular}
\end{table}
The first pattern concerns the fragility of appearance-based models under cross-dataset transfer. When transferred from Sub-NTU to ARAL, ViFi-CLIP and TimeSformer attain 45 to 46\% Top-1 accuracy on the cross-subject split, representing drops of approximately 50 to 54 percentage points from their in-domain Sub-NTU baselines of 95 to 96\%. In the reverse direction, training on ARAL and evaluating on Sub-NTU, pixel-based performance falls further to 22 to 37\%. This asymmetry reflects the well-documented sensitivity of pixel-based models to background statistics and camera characteristics. Training on NTU's greater visual diversity furnishes broader appearance priors that partially transfer to ARAL, whereas models trained on ARAL's more controlled visual conditions encounter a sharper distributional boundary when evaluated under NTU's imaging context. Crucially, both directions confirm that pixel models overfit substantially to source-domain appearance statistics and do not learn representations that transfer reliably to a new capture environment, even when the action label space is identical.

The second pattern concerns the relative cross-dataset stability of pose-centered representations. PoseConv3D operating on 2D joints reaches 61.00\% and 67.22\% on cross-subject and cross-setup splits in the ARAL to Sub-NTU direction, and nearly identical figures of 60.92\% and 63.56\% in the reverse direction. This symmetry is significant: it indicates that geometry-driven representations discard much of the appearance-specific variation that destabilizes pixel models across capture environments, and that the transferable information encoded in skeletal geometry is consistent in both directions. Among 2.5D approaches, SkateFormer is particularly strong when trained on ARAL (62.07\% and 63.58\% to Sub-NTU), but drops to 49.28\% and 44.66\% in the reverse direction, suggesting that ARAL's richer viewpoint coverage and motion statistics yield representations that transfer outward effectively, while NTU-trained representations are less well-adapted to ARAL's kinematic diversity.

Quantifying these differences directly: when evaluated on ARAL after Sub-NTU training, PoseConv3D experiences a drop of approximately 33 percentage points from its in-domain baseline, compared to drops of 50 to 54 points for pixel-based models. A consistent pattern holds on the cross-setup split, where PoseConv3D's degradation of roughly 32 points is substantially smaller than the 49 to 50-point drops observed for TimeSformer and ViFi-CLIP. These are not marginal differences; they represent a fundamental distinction in how modality choice determines generalization capacity.

\begin{figure}[htbp]
    \centering
    \includegraphics[clip,trim={0 0 0 0},width=1.0\columnwidth]{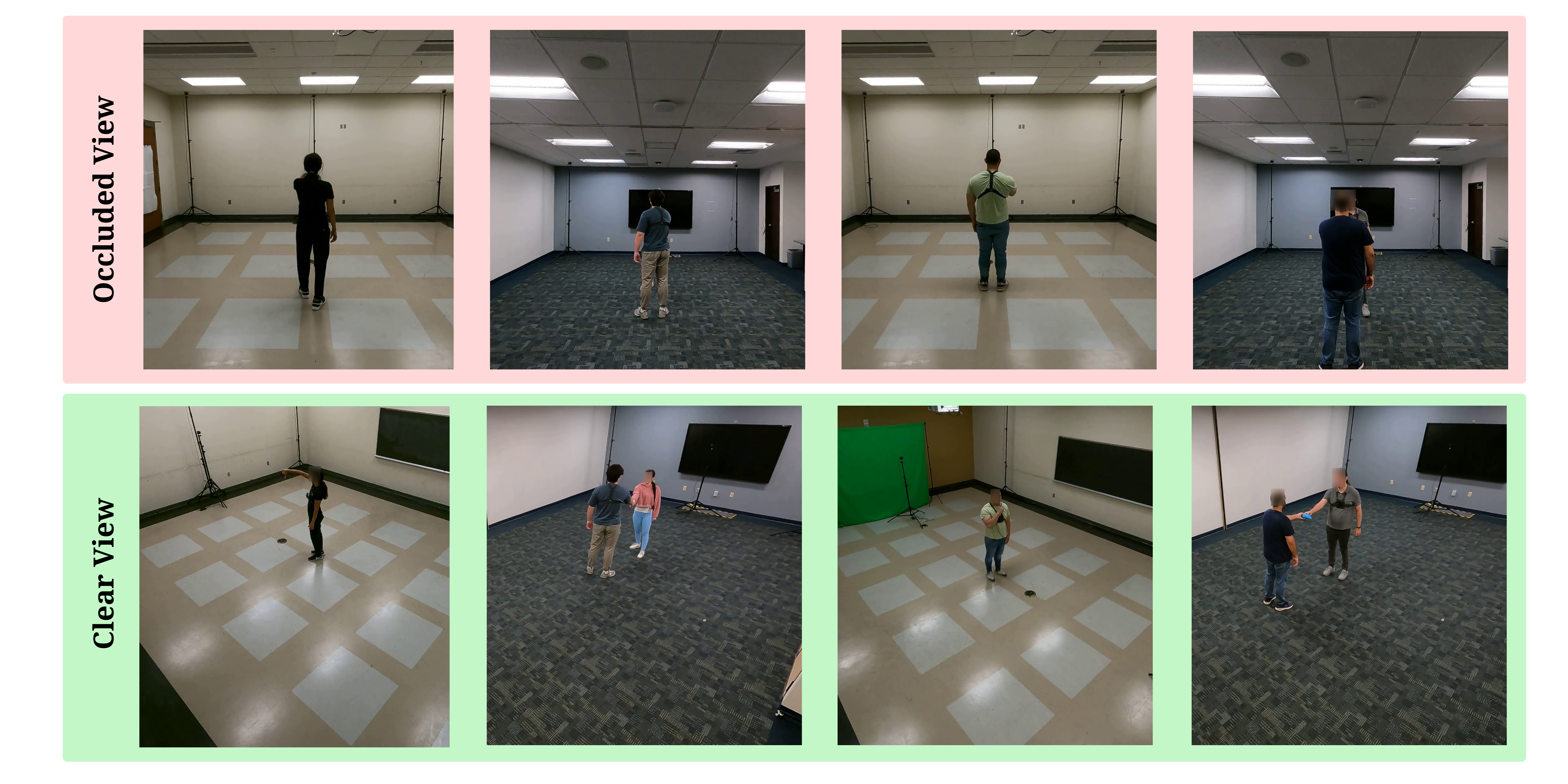}
    \caption{Visualization of the same actions from different viewpoints. The top row shows occluded viewpoints where the action is visually uncertain; the bottom row shows clearer viewpoints of the same actions.}
    \label{fig:failure}
\end{figure}

Jointly, the intra-dataset and inter-dataset results substantiate the three empirical claims advanced in the introduction. First, appearance-based models handle identity change well but degrade substantially under camera placement and scene context shift. Second, skeleton-based methods transfer more reliably across environments, exhibiting smaller and more symmetric degradation. Third, augmenting skeletal representations with depth information improves robustness to viewpoint change. Across all evaluated methods and both transfer directions, every approach incurs accuracy losses relative to its in-domain baseline, but pose-centered representations experience consistently smaller losses than appearance-centered ones. These results demonstrate that ARAL successfully exposes generalization deficiencies that are invisible under conventional in-domain evaluation, and they establish a quantitative foundation for measuring progress toward robust action recognition in real surveillance deployments.

% =========================================================
% Conclusion
% =========================================================
\section{Conclusion and Future Work}
\label{sec:con}
This paper presents ARAL, a large-scale surveillance-oriented RGB+D dataset designed to expose and quantify the generalization failures that standard benchmarks conceal. By capturing every action instance simultaneously from seven time-synchronized cameras spanning eye-level, high-angle, and back-view perspectives across two physically distinct environments, ARAL provides a controlled but operationally representative platform for studying how action recognition models behave when the conditions of deployment differ from those of training.

The evaluation suite accompanying ARAL is structured around this question. Intra-dataset splits isolate subject identity, scene background, and camera viewpoint as independent sources of variation, revealing a clear and quantifiable modality-shift correspondence: appearance-based representations generalize most robustly across subjects, two-dimensional skeletal representations across environments, and depth-augmented 2.5D representations across viewpoints. The inter-dataset transfer protocol, which trains and evaluates models symmetrically across ARAL and a matched NTU RGB+D 120 subset under identical action semantics, makes the cost of this sensitivity concrete. Models that exceed 92\% accuracy in-domain suffer drops of 33 to 54 percentage points under cross-dataset transfer, with appearance-based models degrading most severely and pose-centered representations exhibiting the smallest and most symmetric losses across transfer directions.
These results deliver a finding that has direct implications for how the community builds and evaluates action recognition systems: high in-distribution accuracy is not a reliable indicator of deployment robustness, and scaling within a single dataset does not resolve the underlying problem. Structural representations that prioritize geometry over appearance offer a more stable foundation for cross-domain generalization, but even the best-performing methods in this study leave substantial room for improvement.

ARAL is offered to the research community as both a benchmark and a diagnostic resource. Its design directly supports several open research directions, including shift-aware fusion architectures that explicitly account for the modality-shift correspondence identified here; viewpoint-invariant representation learning enabled by the synchronized multi-angle structure; domain adaptation methods that can be rigorously evaluated under the symmetric cross-dataset protocol; and the development of quantitative generalizability indicators that go beyond the qualitative guidance currently available in AI governance standards\cite{yao2026multimodal}. In particular, ARAL provides a useful foundation for studying the underexplored problem of back-view action recognition. 
As shown in the failure cases, the same action may appear visually uncertain from an occluded or rear viewpoint but become clearer from an alternative view, allowing models to learn action semantics beyond frontal-view cues. By providing the infrastructure for these investigations, ARAL aims to redirect progress in action recognition toward a more demanding and realistic standard, one in which robustness to real deployment conditions is treated as a first-class objective rather than an assumed consequence of benchmark performance.

% =========================================================
% Acknowledgments
% =========================================================

\section*{Acknowledgments}

This research is funded by the United States National Science Foundation (NSF)
under award number 2329816. In addition, this research is IRB approved under
Document Number IRB-23-0945.

% =========================================================
% CRediT Author Statement
% =========================================================

% If individual \credit{} statements are added to the authors above,
% uncomment the following line:
%
% \printcredits

% =========================================================
% Bibliography
% =========================================================

\bibliographystyle{cas-model2-names}
\bibliography{main}

\input{interest}

\end{document}

%% file: interest.tex
\section*{Declaration of competing interest}

The authors declare that they have no known competing financial interests or personal relationships that could have appeared to influence the work reported in this paper.